\RequirePackage{float}
\documentclass{pfia}

\usepackage{amsmath}
\usepackage{amssymb}
\usepackage{booktabs}
\usepackage{multirow}
\usepackage{array}
\usepackage{algorithm}
\usepackage{algpseudocode}
\usepackage{float}
\usepackage{graphicx}
\usepackage{xcolor}

\definecolor{afiablue}{RGB}{61,159,207}
\definecolor{afialightblue}{RGB}{158,193,232}
\definecolor{codepink}{HTML}{CC3399}

\title{FS-Nav: A Parallel Fast-Slow Dual-System Framework for Large-Model-Based Zero-Shot Object Navigation}

\author{%
\parbox{0.94\textwidth}{%
\centering
Enze Zhu\textsuperscript{1,2,3}, Xiaoxuan Liu\textsuperscript{1,2,*}, Zhan Chen\textsuperscript{1,2,3}, Xuyang Li\textsuperscript{1,2,3}, Peirong Zhang\textsuperscript{1,2,3}\\[-1pt]
Yihao Zhao\textsuperscript{1,2,3}, Liheng Zhong\textsuperscript{4}, Lei Wang\textsuperscript{1,2}\\[4pt]
\small
\textsuperscript{1} Aerospace Information Research Institute, Chinese Academy of Sciences\\
\textsuperscript{2} Key Laboratory of Target Cognition and Application Technology (TCAT)\\
\textsuperscript{3} School of Electronic, Electrical and Communication Engineering, University of Chinese Academy of Sciences\\
\textsuperscript{4} China Academy of Electronics and Information Technology\\[4pt]
{\hypersetup{urlcolor=codepink}\urlstyle{same}%
\textnormal{Code: }\url{https://github.com/EnzeZhu2001/FS-Nav}}}}

\date{}

\begin{document}
\raggedbottom
\maketitle
\begingroup
\makeatletter
\long\def\@makefntext#1{\noindent\ignorespaces#1}
\makeatother
\renewcommand{\thefootnote}{}
\footnotetext[0]{* Corresponding author: liuxiaoxuan@aircas.ac.cn\\
Accepted by Pattern Recognition.}
\endgroup

\begin{abstract}
Zero-Shot Object Navigation (ZSON) requires embodied agents to locate goal objects in unfamiliar environments without task-specific training. Existing Large-Model-based (LM-based) ZSON methods can incorporate high-level understanding through commonsense reasoning, but their accuracy gains and practical utility are often offset by high latency. To reconcile this long-standing conflict, we propose FS-Nav, a Fast-Slow dual-system Navigation framework inspired by the dual-process theory of human cognition. This framework decouples the ZSON process into two parallel systems: a fast System 1 for LM-free task execution, and a slow System 2 for LM-based scene reasoning. Specifically, we design an Asynchronous and Efficient Scene Graph (AESG) construction approach that enables asynchronous scene context processing in System 2, thereby facilitating effective collaboration between the dual systems despite their different operating rhythms. We further devise a Mode-Adaptive Coordinator (MAC) to adaptively regulate the interaction mode between the dual systems, balancing navigation accuracy and execution efficiency. Extensive experiments across the MP3D, HM3D, and RoboTHOR benchmarks demonstrate that FS-Nav achieves the strongest ZSON performance while maintaining high practical efficiency.
\end{abstract}

\section{Introduction}\label{intro}
Embodied intelligence, as the physical manifestation of intelligent systems, is important for many real-world applications. Object navigation is a fundamental task for embodied intelligence, requiring the embodied agent to locate category-specified objects without prior exploration~\cite{anderson2018evaluation}. This capability is a critical prerequisite for downstream interactions such as manipulation and collaboration. However, owing to the diversity and uncertainty of task environments, conventional object navigation methods~\cite{mousavian2019visual,chaplot2020semexp} usually rely heavily on task-specific training, resulting in high cost and limited generalization. Such limitations significantly hinder their reliable deployment in practical scenarios. To overcome these issues, Zero-Shot Object Navigation (ZSON) has emerged as a promising paradigm~\cite{majumdar2022zson}, enabling the agent to navigate in unfamiliar scenes without ObjectNav-specific navigation training.

Existing ZSON methods typically follow one of two technical paradigms. The LM-free paradigm prioritizes computational efficiency. Early approaches~\cite{majumdar2022zson} mainly rely on open-vocabulary perception for zero-shot decision-making. To improve decision accuracy, subsequent works introduce geometric occupancy maps to support Frontier-Based Exploration (FBE)~\cite{gadre2023cow}, and further augment these map representations with scene semantics~\cite{yokoyama2024vlfm,zhang2025apexnav}. In contrast, LM-based methods leverage Large Language Models (LLMs) and Vision-Language Models (VLMs) for in-depth scene reasoning. Initial attempts~\cite{zhou2023esc,yu2023l3mvn} focus on reasoning about scene semantic relationships, while more recent works structure scene contexts with topological descriptions~\cite{wu2024voronav}, scene graphs~\cite{yin2024sgnav,yin2025unigoal}, or multi-modal maps~\cite{zhong2024topvnav} to support more informed decision-making.

Despite these advances, a critical dilemma remains: LM-free methods can achieve high efficiency but often lack the reasoning depth required in complex scenarios, whereas LM-based methods offer stronger reasoning capabilities but suffer from significant latency. Therefore, jointly achieving both efficiency and accuracy within a unified framework remains challenging. More importantly, the key issue is not only whether cognitive reasoning should be introduced, but also how structured reasoning should be coupled with reactive navigation execution. Recent studies on embodied navigation have explored diverse strategies to improve task efficiency~\cite{zhu2025mtu3d,zhou2025fsr,qiao2023vlnpetl,zhang2024uni,wang2024karma,zhong2025p3nav,mohammadi2025parameter}. However, the effective integration of low-latency execution with in-depth reasoning remains insufficiently explored.

\begin{figure*}[t]
\centering
\includegraphics[width=0.9\textwidth]{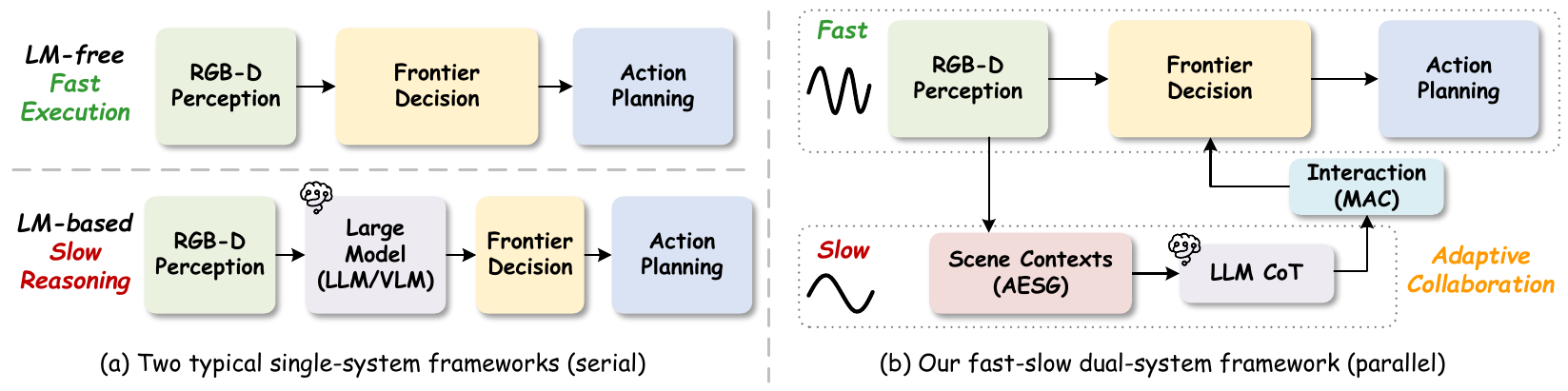}
\caption{Architectural difference between (a) existing typical single-system frameworks which are serial, and (b) our fast-slow dual-system framework that is designed as parallel for adaptive system collaboration.}
\label{fig:intro}
\end{figure*}

To this end, inspired by the dual-process theory of human slow and fast thinking~\cite{kahneman2011thinking}, we propose FS-Nav, a novel fast-slow dual-system framework for ZSON. As illustrated in Figure~\ref{fig:intro}, unlike existing serial frameworks that must wait for LM-based reasoning, FS-Nav is designed as a parallel architecture. It decouples slow LM-based reasoning from fast task execution into two parallel systems, thereby improving the trade-off between navigation accuracy and computational efficiency. Furthermore, to bridge the fast-slow frequency gap, we design an Asynchronous and Efficient Scene Graph (AESG) construction approach that enables System 2 to asynchronously and efficiently represent scene contexts through caching, sparsification and distillation. Based on the serialized AESG, System 2 then performs LLM-based Chain-of-Thought (CoT) reasoning for scene understanding. To facilitate flexible adaptation to diverse navigation scenarios, we further devise a Mode-Adaptive Coordinator (MAC), which regulates mode switching through an entry assessment on newly detected objects and an exit assessment on local frontier scores.

Our contributions can be summarized as follows: 
\begin{itemize}
\setlength{\itemsep}{0.15\baselineskip}
\setlength{\topsep}{2pt}
\setlength{\partopsep}{0pt}
\setlength{\parskip}{0pt}
\setlength{\parsep}{0pt}
\item We propose \textbf{FS-Nav}, a \textbf{F}ast-\textbf{S}low dual-system \textbf{Nav}igation framework that decouples ZSON into a fast execution engine (System 1) and a slow LM-based reasoner (System 2). This design alleviates the dilemma between fast responsiveness and slow reasoning in current LM-based ZSON methods.
\item We design \textbf{AESG}, an \textbf{A}synchronous and \textbf{E}fficient \textbf{S}cene \textbf{G}raph construction approach for System 2. By introducing keyframe caching, sparsified construction, and efficient relation modeling, AESG enables effective collaboration between the fast-slow systems despite their different operating frequencies.
\item We devise \textbf{MAC}, a \textbf{M}ode-\textbf{A}daptive \textbf{C}oordinator for dual-system interaction. This module adaptively regulates the transition between asynchronous and synchronous interaction according to the expected value of System 2 intervention, thereby balancing accuracy and efficiency.
\item Extensive benchmark and ablation experiments demonstrate that FS-Nav achieves strong navigation accuracy and practical efficiency while preserving broad compatibility with LM-free ZSON baselines.
\end{itemize}

\section{Related Work}\label{relatedwork}
\subsection{Zero-Shot Object Navigation}
Zero-shot object navigation is a critical capability that enables embodied agents to generalize to unfamiliar or unpredictable environments. Existing methods can be broadly categorized according to whether they rely on large-model-driven reasoning during online navigation, namely LM-free methods and LM-based methods.

LM-free ZSON methods prioritize computational efficiency and instant decision-making. Early approaches mainly rely on open-vocabulary perception, such as using CLIP~\cite{radford2021clip} to guide zero-shot decisions~\cite{majumdar2022zson}. To enhance spatial understanding and systematic exploration, Gadre et al.~\cite{gadre2023cow} introduce occupancy maps combined with FBE into ZSON. Subsequent works further enrich geometric representations with richer scene context. Yokoyama et al.~\cite{yokoyama2024vlfm} encapsulate observation-level scene context into a Value Map, providing more informative guidance for ZSON. More recently, ApexNav~\cite{zhang2025apexnav} extends this line with target-centric semantic fusion and further leverages offline LLM reasoning to inject semantic priors. Overall, these methods emphasize responsiveness, but their scene understanding often remains limited to local perceptual cues and lightweight semantic augmentation, which may be insufficient for robust decision-making in complex or semantically ambiguous environments.

In contrast, LM-based ZSON methods exploit the reasoning ability and world knowledge of large models during online navigation. Early works such as ESC~\cite{zhou2023esc} and L3MVN~\cite{yu2023l3mvn} establish this LM-based paradigm, which has since evolved toward more structured representations for reasoning. Wu et al.~\cite{wu2024voronav} apply Voronoi diagrams to describe scene context for structured LLM prompting. Kuang et al.~\cite{kuang2024openfmnav} further broaden the reasoning scope by using LLMs to interpret more complex free-form instructions. More recently, the integration of Large Vision-Language Models (LVLMs) has further expanded this paradigm. Zhong et al.~\cite{zhong2024topvnav} feed a top-view scene map into the LVLM for direct spatial reasoning. Yin et al.~\cite{yin2024sgnav,yin2025unigoal} adopt scene graphs as an alternative structured representation, which supports LM-friendly decision-making and can also be constructed with LVLMs. These methods provide richer scene-level reasoning, but usually at the cost of higher online computation.

These two paradigms reveal a clear trade-off: LM-free methods are efficient but less expressive in reasoning, whereas LM-based methods are more semantically powerful but substantially slower. Our work addresses this trade-off through a fast-slow dual-system framework that decouples reactive execution from cognitive reasoning and coordinates their interaction adaptively.

\subsection{Strategies for Computation-Efficient Navigation}
Embodied navigation requires practical efficiency for online deployment. Recent methods have sought to improve such efficiency by targeting two main bottlenecks: reasoning latency and information redundancy.

The first category focuses on efficient reasoning design. Zhu et al.~\cite{zhu2025mtu3d} propose a unified framework that bridges passive visual grounding with active exploration through grounded training, enabling trajectory generation without computation-intensive reasoning. Zhang et al.~\cite{zhang2025apexnav} design an adaptive exploration strategy that conditionally switches between fast geometric exploration and computation-intensive reasoning according to the richness of semantic cues. Similarly, Zhou et al.~\cite{zhou2025fsr} introduce a fast-slow navigation architecture in which a fast matching module significantly reduces the information volume for subsequent slow reasoning. Wang et al.~\cite{wang2026magic} improve reasoning efficiency with a meta-ability guided interactive chain-of-distillation strategy to obtain compact navigation agents from larger teacher models. They further propose CLASH~\cite{wang2025clash} to explore large-small collaborative reasoning for more efficient vision-and-language navigation.

The second category focuses on mitigating information redundancy. Qiao et al.~\cite{qiao2023vlnpetl} apply parameter-efficient transfer learning to transfer knowledge from large-scale pre-trained models into smaller navigation modules, thereby reducing the cost of task-specific adaptation. Zhang et al.~\cite{zhang2024uni} extend video-based LVLMs with an online token-merge strategy that spatiotemporally consolidates similar tokens from the video stream, enabling more efficient LVLM inference. Wang et al.~\cite{wang2024karma} propose an adaptive memory replacement policy that dynamically filters unessential information to improve LLM inference efficiency. Likewise, Zhong et al.~\cite{zhong2025p3nav} introduce a 3D-aware history sampling strategy that reduces redundant observations by filtering out spatially similar frames.

However, existing strategies largely remain within serial pipelines. Once LM-based reasoning participates in decision-making, the latency remains coupled with execution. In contrast, our FS-Nav introduces a parallel fast-slow dual-system architecture that decouples slow reasoning from the fast execution loop during navigation.

\section{Task Formulation}\label{formulation}

In an unfamiliar environment, the ZSON task requires an embodied agent to navigate to a category-specified object without ObjectNav-specific navigation training. Initialized with a natural language prompt of the goal category, at every step $s$, the agent perceives its surroundings through an ego-centric RGB-D observation, and then performs decision-making based on scene information analysis. Finally, it executes the parsed action within a fixed discrete action space $\mathcal{A}$ to approach a goal of the prompted category. Task success is achieved if the agent stops within $\tau_\text{success}$ meters to the goal object in no more than $\tau_\text{step}$ steps. Otherwise, task failure occurs. Concrete parameter values are provided in Sec.~\ref{detail}.

\section{Methodology}\label{method}
\begin{figure*}[t]
\centering
\includegraphics[width=\textwidth]{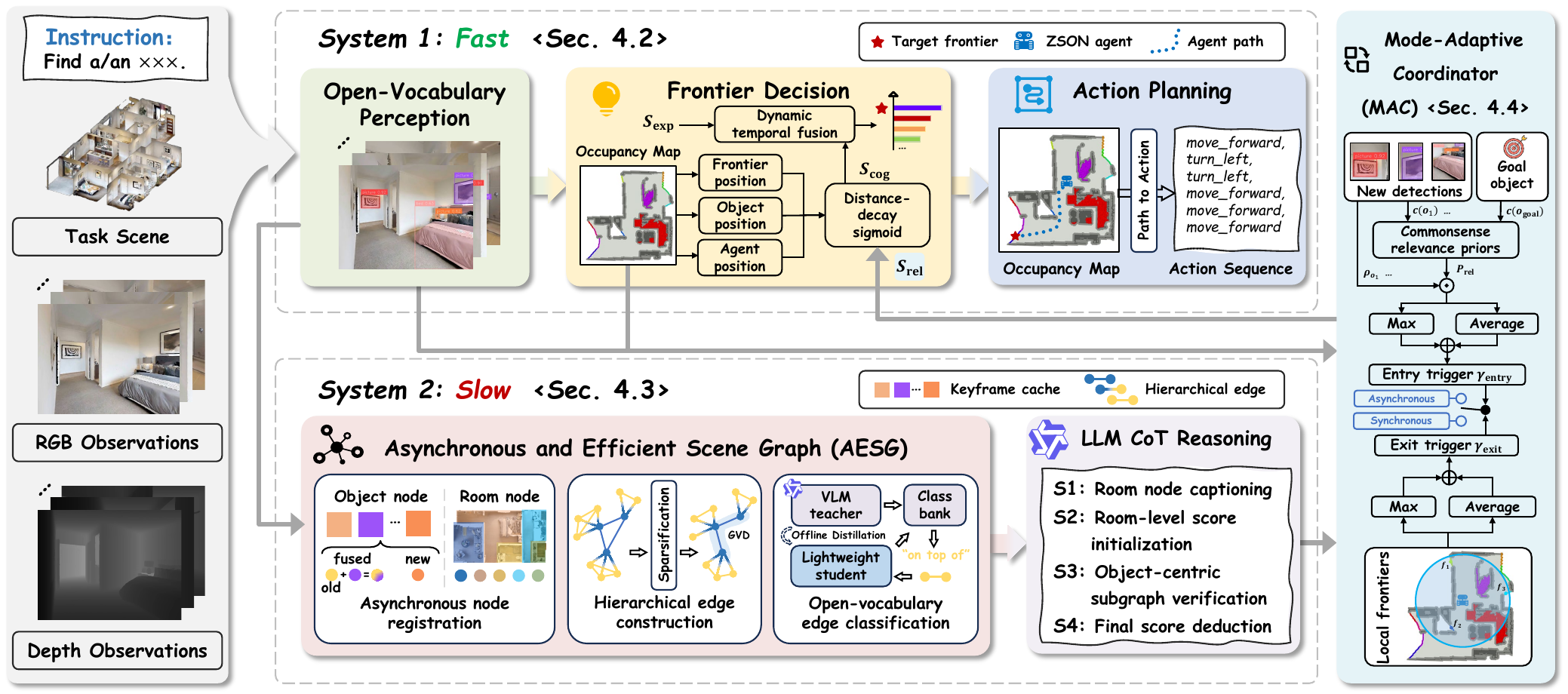}
\caption{Overview of the proposed FS-Nav framework, which consists of a reactive fast system (System 1), a cognitive slow system (System 2), and a Mode-Adaptive Coordinator (MAC) for fast-slow collaboration.}
\label{fig:overview}
\end{figure*}
\subsection{Framework Overview}

The overview of our FS-Nav framework is illustrated in Figure~\ref{fig:overview}, which comprises three synergistic components: a reactive System 1 for low-latency navigation execution, a cognitive System 2 for in-depth scene reasoning, and a Mode-Adaptive Coordinator (MAC) that dynamically regulates their interaction.

In FS-Nav, System 1 (Sec.~\ref{fast}) functions as an LM-free execution engine, continuously orchestrating perception, frontier decision, and action planning. Every time the reasoning result $S_\text{rel}$ is available, System 1 incorporates it from System 2, which is translated into a cognitive heuristic and fused with the intrinsic score $S_\text{exp}$ to guide frontier decision. System 2 (Sec.~\ref{slow}) focuses on LM-based deliberate reasoning. It first abstracts the perception with an Asynchronous and Efficient Scene Graph (AESG) construction approach, leveraging asynchronous node registration, hierarchical edge construction, and open-vocabulary edge classification for scene structuring. Grounded on this structural representation, the LLM then performs CoT reasoning to generate object-level cognitive guidance, which is used by System 1 to inform frontier decision. To balance efficiency and accuracy, the MAC (Sec.~\ref{mac}) adaptively switches system interaction between asynchronous and synchronous modes. This coordinator monitors both the exploration potential and frontier expectation to trigger mode transitions. The dual-system ZSON loop of our FS-Nav framework is formalized in Algorithm~\ref{alg:fsnav}.

\begin{algorithm*}[t]
\caption{FS-Nav Dual-System Navigation with MAC.}
\label{alg:fsnav}
\begin{algorithmic}[1]
\Require RGB-D observation, goal object category $c(o_{\text{goal}})$, step threshold $\tau_{\text{step}}$, success distance threshold $\tau_\text{success}$ 
\Ensure Action sequence $\mathcal{A}_{0:T}$
\State \textbf{Init:} Occupancy map $\leftarrow \emptyset$, scene graph $\mathcal{G} \leftarrow \emptyset$, mode $\leftarrow$ \textit{Async}, latest guidance $S_{\text{rel}} \leftarrow 0$, current step $s \leftarrow 0$, latest processed step $s_k \leftarrow 0$, goal distance $D \leftarrow \text{inf}$
\While{$s < \tau_{\text{step}}$ and $D > \tau_\text{success}$}
    \State Update the occupancy map, extract new detections $\mathcal{O}_{\text{new}}$, and push valid observations into the keyframe cache; Asynchronously process cached keyframes to update AESG and maintain the latest tuple $(\mathcal{G}_{s_k}, S_{\text{rel}}, s_k)$
    \State $\gamma_{\text{entry}} \leftarrow \text{\textsc{EntryTrigger}}(\mathcal{O}_{\text{new}})$
    \If{$\gamma_{\text{entry}} > \tau_\text{entry}$}
        \State mode $\leftarrow$ \textit{Sync}
    \EndIf
    \If{mode == \textit{Sync}}
        \State Wait until fresh guidance of the current step is available, i.e., until $s_k = s$
    \EndIf
    \State $\Delta s \leftarrow s - s_k$; compute $S_{\text{cog}}(f_i)$ from $S_{\text{rel}}(o_j)$ with distance-decay sigmoid
    \State Fuse the System 1 intrinsic exploration score $S_{\mathrm{exp}}$ and  the System 2 guidance score $S_{\mathrm{cog}}(f_i)$: $S(f_i) \leftarrow \lambda(\Delta s)\, S_{\text{cog}}(f_i) + \big(1-\lambda(\Delta s)\big)\, S_{\text{exp}}(f_i)$
    \State Select the target frontier $f^* \leftarrow \operatorname*{argmax}_{f_i} S(f_i)$
    \State Plan a cost-aware A* path $\pi^*$ to $f^*$, parse $\pi^*$ into $\mathcal{A}_{s:s'}$, and execute them
    \State $s \leftarrow s'$
    \State $\gamma_{\text{exit}} \leftarrow \text{\textsc{ExitTrigger}}(\mathcal{F}_{\text{local}})$
    \If{mode == \textit{Sync} and $\gamma_{\text{exit}} < \tau_\text{exit}$}
        \State mode $\leftarrow$ \textit{Async}
    \EndIf
\EndWhile
\end{algorithmic}
\end{algorithm*}

\subsection{Reactive Modular Execution Pipeline for System 1}\label{fast}

According to the dual-process theory of human cognition~\cite{kahneman2011thinking}, System 1 in our FS-Nav framework functions as the fast, reactive execution engine. It is responsible for rapid sensory processing and immediate navigational responses, decoupling low-level execution from the latency of cognitive reasoning. Consequently, the overall efficiency of FS-Nav hinges primarily on the responsiveness of System 1. To guarantee low-latency reactive execution, we formulate an LM-free modular ZSON pipeline as the foundation of System 1, which executes through a streamlined sequence of perception, decision, and planning. 

Initially, in the open-vocabulary visual perception module, we adopt YOLOv7~\cite{wang2023yolov7} and Grounding-DINO~\cite{liu2024groundingdino} for object detection alongside Mobile-SAM~\cite{zhang2023faster} for instance segmentation. By combining these masks with aligned depth maps, the detected instances are re-projected into a continuously accumulated 3D point cloud, which is then flattened into a 2D bird's-eye-view (BEV) occupancy map. Beyond updating the map, this continuous perceptual stream also serves as the input for System 2 to construct scene representation (detailed in Sec.~\ref{slow}). Subsequently, an FBE module~\cite{yamauchi1997frontier} identifies boundaries between explored and unexplored regions, which further scores these candidate frontiers to determine the next exploration target. To navigate to the selected target efficiently and safely, following ApexNav~\cite{zhang2025apexnav}, we finally employ a cost-aware A* path planner. By evaluating candidate actions through the efficiency-safety cost formulation, it computes a passable path within the predefined action space $\mathcal{A}$.

To seamlessly integrate the high-level cognitive guidance from System 2 without disrupting the reactive loop of System 1, we upgrade the conventional FBE module into a pivotal interaction bridge between the dual systems. While LM-free FBE typically incorporates basic frontier scoring, it often lacks deep cognitive understanding. We upgrade this module by explicitly injecting System 2's cognitive insights into the scoring process. Specifically, System 2 performs LM-based reasoning over the structured scene contexts, assigning a goal-relevance score $S_\text{rel}(o_j) \in [0,1]$ to each registered object $o_j$. During frontier scoring, System 1 transforms the object-centric score into a frontier-centric heuristic, defined as cognitive frontier score $S_\text{cog}(f_i)$. Given a candidate frontier $f_i$, we first establish an adaptive distance threshold $\tau_d(f_i)$ to strictly bound the spatial influence of surrounding objects:
\begin{equation}
    \tau_d(f_i) = \max(0.5 \times \|\mathbf{p}_a - \mathbf{p}_{f_i}\|, d_{\text{n}})
    \label{eq:threshold}
\end{equation}
where $\mathbf{p}_a$ denotes the agent position, $\mathbf{p}_{f_i}$ is the world coordinate of frontier $f_i$, and $d_{\text{n}}$ represents a predefined neighborhood radius. This threshold $\tau_d(f_i)$ determines a distance-decay weight $W_{f_i}(o_j)$ for each object $o_j$:
\begin{equation}
    W_{f_i}(o_j) =
    \begin{cases}
        \displaystyle e^{-d_{f_i,o_j}/\tau_d(f_i)},
        & d_{f_i,o_j} \le \tau_d(f_i), \\[2pt]
        0, & \text{otherwise}.
    \end{cases}
\label{eq:weight}
\end{equation}
where $d_{f_i,o_j}=\|\mathbf{p}_{f_i} - \mathbf{p}_{o_j}\|$ is the Euclidean distance between the frontier and the object's centroid $\mathbf{p}_{o_j}$. This weighting mechanism quantifies the decision-making influence of different objects within the neighborhood of $f_i$. Ultimately, $S_\text{cog}(f_i)$ is derived via a distance-decay sigmoid function:
\begin{equation}
    S_\text{cog}(f_i) = \sigma\!\left(
    \alpha \sum_j W_{f_i}(o_j) S_\text{rel}(o_j) - \beta
    \right)
\label{eq:sigmoid}
\end{equation}
Unlike standard sigmoid function $\sigma(x)=1/(1+e^{-x})$, we introduce a bias term $\beta$ to shift the activation midpoint, and a relevant coefficient $\alpha = {2\beta}/{\sum W_{f_i}(o_j)}$ to strictly normalize the weighted sum into $[0, 2\beta]$.  When $\sum W_{f_i}(o_j)=0$, we set $S_\text{cog}(f_i)=\sigma(-\beta)$. Thus, the input to this exponential function is shifted to a symmetric interval of $[-\beta, \beta]$. Since both the distance-decay weight $W_{f_i}(o_j)$ and goal-relevance score $S_\text{rel}(o_j)$ are non-negative, without this adjustment, the sigmoid output would be restricted to $[0.5, 1)$. Consequently, even a frontier with zero goal-relevance would be assigned an unmerited base score of $0.5$. On the contrary, our design effectively expands the value range of $S_\text{cog}(f_i)$ to $[\sigma(-\beta), \sigma(\beta)]$ (i.e., $[0.007,0.993]$ as we set $\beta=5$), which ensures a higher distinguishability between irrelevant background noise and potentially optimal targets.

The final score $S(f_i)$ for frontier $f_i$ is then calculated through a dynamic temporal fusion of the cognitive guidance $S_\text{cog}(f_i)$ from System 2 and the basic exploration score $S_\text{exp}(f_i)$ of System 1:
\begin{equation}
\begin{aligned}
    S(f_i) ={}& \lambda(\Delta s) \cdot S_\text{cog}(f_i) \\
    &+ \bigl(1 - \lambda(\Delta s)\bigr) \cdot S_\text{exp}(f_i)
\end{aligned}
\label{eq:fusion}
\end{equation}
where $\lambda(\Delta s)$ represents the temporal reliability of the latest available System 2 guidance. Here, $\Delta s=s-s_k$ denotes the staleness of this guidance, where $s$ is the current System 1 step and $s_k$ is the latest step processed by System 2, rather than a fixed invocation interval. We formulate $\lambda(\Delta s)$ as an exponential decay:
\begin{equation}
    \lambda(\Delta s) = \exp(-k\Delta s)
    \label{eq:lambda_decay} 
\end{equation} 
where $k$ denotes the decay rate. System 1 then selects the highest-scored frontier $f^*=\operatorname*{argmax}_{f_i} S(f_i)$ as its next target. 
Within our FS-Nav framework, this hybrid scoring mechanism allows System 2's cognitive reasoning to concisely guide System 1's low-latency exploration, while attenuating its influence as the guidance becomes stale.

\subsection{Asynchronous and Efficient Scene Graph Construction for System 2}\label{slow}

In our fast-slow dual-system framework, System 2 is dedicated to deliberate, high-level cognitive reasoning~\cite{kahneman2011thinking}. To empower System 2 with structured scene contexts for cognitive reasoning, we formulate the scene representation as a hierarchical scene graph construction problem. However, operating the dual system in parallel inherently introduces frequency mismatch. System 2 must possess the capability to asynchronously analyze perceptual information from System 1 with high efficiency. If graph construction and reasoning incur excessive latency, the delayed cognitive feedback becomes obsolete, hindering rather than guiding System 1 execution. Therefore, for System 2, we design an Asynchronous and Efficient Scene Graph (AESG) construction approach driven by keyframe caching and multimodal knowledge distillation.

In AESG, the environment is structured as a dynamic hierarchical graph $\mathcal{G}_t = (\mathcal{V}^R_t \cup \mathcal{V}^O_t, \mathcal{E}^{RR}_t \cup \mathcal{E}^{RO}_t \cup \mathcal{E}^{OO}_t)$. The subscript $t$ represents the latest navigation step that has been integrated into the scene graph, grounding the staleness $\Delta s$ evaluated during FBE decision. $\mathcal{V}^R_t$ and $\mathcal{V}^O_t$ denote the sets of room nodes and object nodes, respectively. The structural topology is defined by inter-room navigability edges $\mathcal{E}^{RR}_t \subseteq \mathcal{V}^R_t \times \mathcal{V}^R_t$, cross-level inclusion edges $\mathcal{E}^{RO}_t \subseteq \mathcal{V}^R_t \times \mathcal{V}^O_t$, and intra-level relation edges $\mathcal{E}^{OO}_t \subseteq \mathcal{V}^O_t \times \mathcal{V}^O_t$. To efficiently support the initialization and incremental update of $\mathcal{G}_t$, we decompose the AESG approach into three stages: (1) asynchronous node registration via keyframe caching; (2) hierarchical edge construction via topology sparsification; and (3) open-vocabulary edge classification via multimodal distillation.

\subsubsection{Asynchronous Node Registration via Keyframe Caching}
\begin{figure*}[t]
\centering
\includegraphics[width=\textwidth]{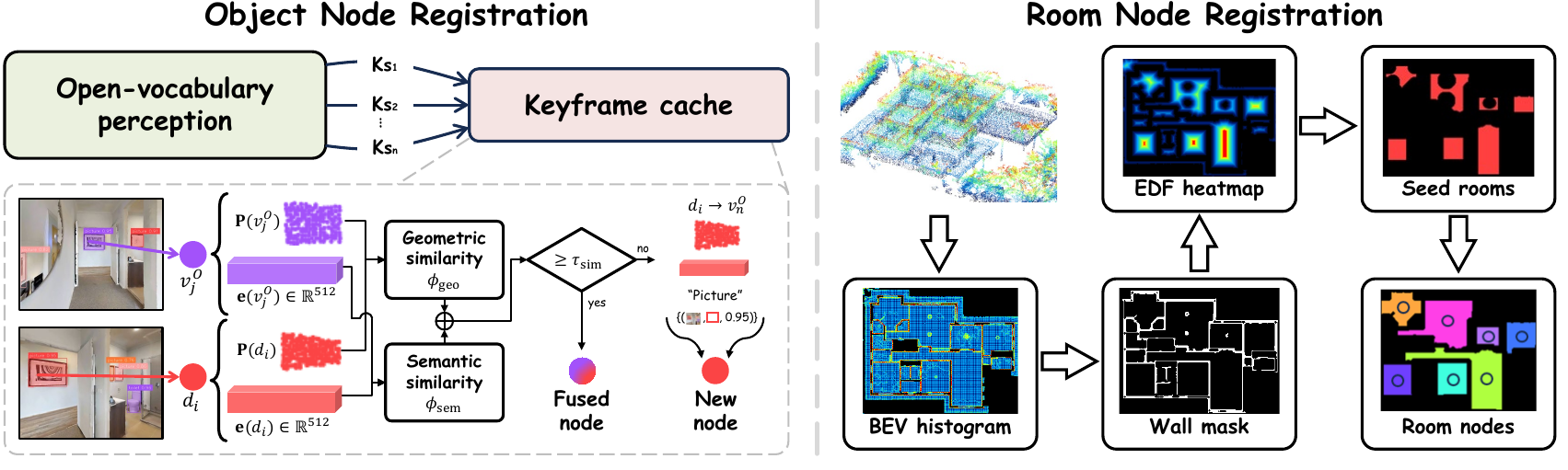}
\caption{Asynchronous node registration of the AESG approach. To preserve the hierarchical nature of scene graph, node registration is conducted hierarchically. The left panel illustrates the pipeline for fusing or initializing object nodes, whereas the right panel demonstrates the progressive registration of room nodes.}
\label{fig:node}
\end{figure*}
The asynchronous node registration pipeline of AESG approach is shown in Figure~\ref{fig:node}. To achieve asynchronous decoupling between the dual systems, our AESG introduces a keyframe caching mechanism tailored for object node registration. When the observation at navigation step $s$ reports new valid object-level detections, System 2 will temporarily save its corresponding information (i.e., RGB-D frame, camera parameters, bounding boxes, and categorical labels) into an asynchronous cache without disrupting System 1, and assigns $s$ as the unique temporal tag for this specific keyframe $K_s$. Once the previous batch processing finishes and the cache retains more than 2 keyframes, System 2 will fetch them to initiate a new batch of node registration. To prevent redundant registrations, AESG evaluates the object novelty of each batched object detection $d_i \in K_s$ against current object node set $\mathcal{V}^O_{t}$. Specifically, leveraging the aligned depth map and camera parameters, the 2D instance mask of $d_i$ is re-projected into a 3D point cloud $\mathbf{P}(d_i)$. For its semantic representation, the individual RGB crop of $d_i$ is also encoded into an L2-normalized vector $\mathbf{e}(d_i)$ via a frozen CLIP ViT-B/32 model~\cite{radford2021clip}. Meanwhile, to preserve compact visual evidence for subsequent edge-level reasoning, we attach a temporary visual-context memory to the current detection: $\mathcal{M}(d_i)=\{(I, b^I_i, \rho^I_i)\}$, where $I$ denotes the RGB image of keyframe $K_s$ in which $d_i$ is observed, $b_i^I$ denotes the 2D bounding box of $d_i$ in $I$, and $\rho_i^I$ is the corresponding detection confidence used only to rank supporting observations during memory update. Subsequently, we assess the similarity between $d_i$ and its spatially overlapped nodes $v^O_j \in \mathcal{V}^O_{t}$. The geometric similarity $\phi_\text{geo}(d_i, v^O_j) \in [0,1]$ is formulated as nearest-neighbor ratio between their respective point clouds, and the semantic similarity $\phi_\text{sem}(d_i, v^O_j) \in [0,1]$ is quantified by a normalized cosine similarity:
\begin{equation}
\label{eq:obj_sim}
\begin{gathered}
    \phi_\text{geo}(d_i, v^O_j) =
    \frac{\sum\limits_{p \in \mathbf{P}(d_i)} \mathbb{I}\!\bigl[
    \min\limits_{q \in \mathbf{P}(v^O_j)} \|p-q\|_2 \le \tau_\text{nn}
    \bigr]}{|\mathbf{P}(d_i)|},\\
    \phi_\text{sem}(d_i, v^O_j) =
    \frac{\mathbf{e}(d_i)^\top \mathbf{e}(v^O_j)}{2} + \frac{1}{2}.
\end{gathered}
\end{equation}
where $\tau_\text{nn}$ is a nearest neighbor threshold. Here, the standard cosine similarity in $\phi_\text{sem}$ is linearly scaled to $[0, 1]$ to ensure scale consistency with $\phi_\text{geo}$. Then, the overall similarity is scored as $\Phi(d_i, v^O_j) = \phi_\text{geo}(d_i, v^O_j) + \phi_\text{sem}(d_i, v^O_j)$. Governed by a greedy assignment strategy, if $d_i$ is successfully associated with a registered node $v^O_j$ (i.e., $\max \Phi(d_i, v^O_j) \ge \tau_\text{sim}$), it will be fused into this specific node as follows:
\begin{equation}
\begin{aligned}
    \mathbf{e}(v^O_j)
    &= \frac{n_{v^O_j}\mathbf{e}(v^O_j) + \mathbf{e}(d_i)}{n_{v^O_j}+1}, \\
    \mathbf{P}(v^O_j)
    &= \operatorname{Downsample}\bigl(\mathbf{P}(v^O_j) \cup \mathbf{P}(d_i)\bigr)
\end{aligned}
\label{eq:obj_fuse}
\end{equation}
where $n_{v^O_j}$ denotes the historical association count of node $v^O_j$. Its visual-context memory is updated in the same fusion step as
\begin{equation}
    \mathcal{M}(v^O_j)=\operatorname{Top3}\big(\mathcal{M}(v^O_j)\cup \mathcal{M}(d_i)\big)
\end{equation}
where $\operatorname{Top3}(\cdot)$ retains the three supporting observations with the highest detection confidence. Conversely, unassociated object detections are registered as new object nodes. Each new object node $v^O_n$ is represented as a state tuple $v_n=\langle \mathbf{P}(v^O_n), \mathbf{e}(v^O_n), c(v^O_n), \mathcal{M}(v^O_n) \rangle$, encapsulating its point cloud, semantic embedding, categorical label inherited from the observation, and visual-context memory initialized as $\mathcal{M}(v^O_n)=\mathcal{M}(d_i)$, respectively. Upon successful integration of this batch, the scene graph $\mathcal{G}_{t}$ is updated to its latest state $\mathcal{G}_{s_k}$, where $s_k$ is the aforementioned temporal tag of the latest processed keyframe.

To preserve the hierarchical nature of scene information, AESG further transitions to register a set of room nodes $\mathcal{V}^R_{s_k}$ based on the scene geometry. The accumulated 3D point cloud in System 1 is reused to construct a 2D BEV histogram, from which we extract a binary wall skeleton mask. Subsequently, we quantify a Euclidean Distance Field (EDF) over this mask. Letting $M_w$ denote the wall skeleton mask, EDF assigns each free-space pixel $p$ a distance value $D(p)=\min_{q \in M_w} \|p - q\|_2$. By identifying isolated local maxima within this distance field as seed rooms, the Watershed algorithm~\cite{werby24hovsg} is applied to derive distinct 2D room masks. Deterministic cross-level inclusion edges $e^{RO}_{ij} \in \mathcal{E}^{RO}_{s_k}$ are then established based on spatial containment. This hierarchical affiliation structurally partitions the global object set into disjoint subgraphs: $\mathcal{V}^O_{s_k} = \bigcup_{r \in \mathcal{V}^R_{s_k}} \mathcal{V}^O_{(r)}$. It should be emphasized that this partition serves purely as a spatial constraint for object node clustering, deferring concrete room-type identification to subsequent LLM reasoning based on the contained object nodes.

\subsubsection{Hierarchical Edge Construction via Topology Sparsification}\label{spar}

\begin{figure}[t]
\centering
\includegraphics[width=\columnwidth]{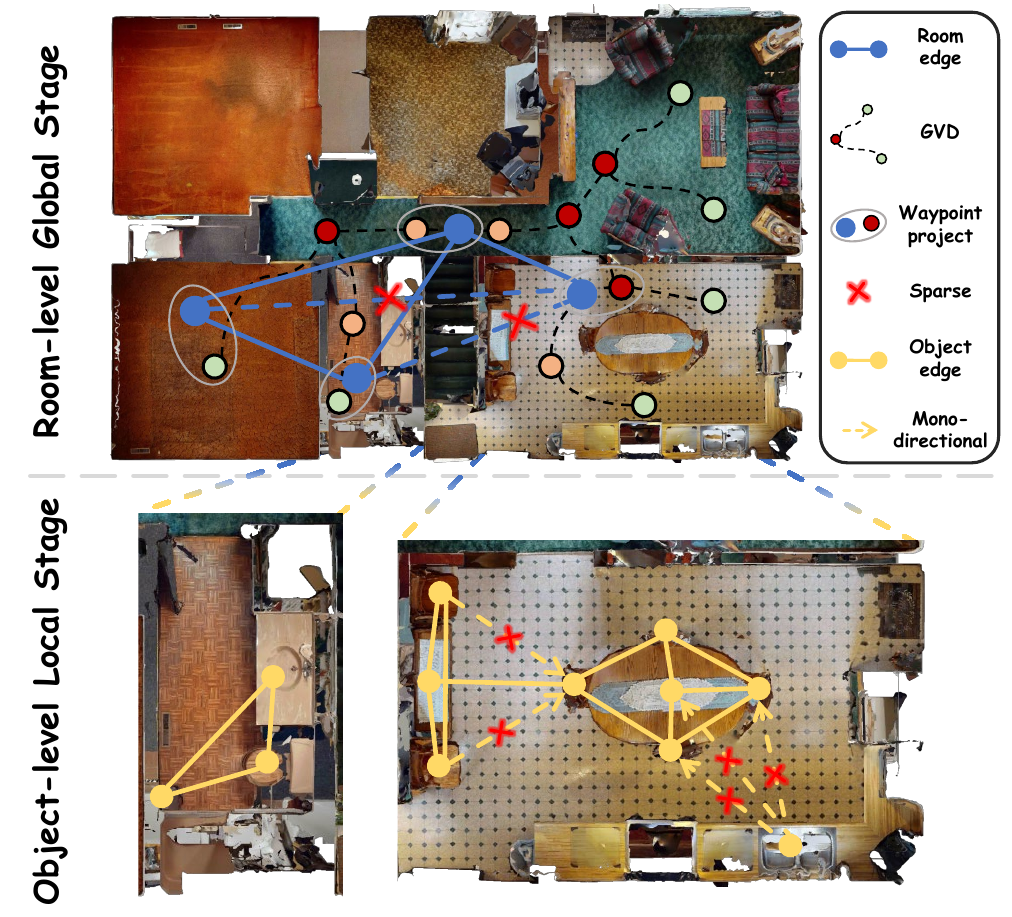}
\caption{Two-stage hierarchical topology sparsification strategy for AESG edge construction. The upper panel illustrates the global stage, where inter-room navigability edges are constructed and sparsified based on a Generalized Voronoi Diagram (GVD). The lower panel exemplifies the local stage for intra-room object edge construction: the left room depicts the fully connected configuration for sparse nodes (i.e., $|\mathcal{V}^O_{(r)}| \le K$), whereas the right room comprehensively demonstrates the mutual-$K$-nearest-neighbor sparsification.}
\label{fig:spar}
\end{figure}

After asynchronous node registration, constructing edges for all nodes can introduce severe computational redundancy. Such an exhaustive process significantly compromises the efficiency required by AESG. Therefore, as illustrated in Figure~\ref{fig:spar}, we design a two-stage hierarchical topology sparsification strategy to mitigate edge construction inefficiency.

In the first global stage, our AESG focuses on establishing connectivity between room nodes. Since System 2 targets embodied navigation, the inter-room edge construction is designed to follow physical navigability rather than spatial proximity. Specifically, we duplicate the 2D occupancy map maintained in System 1 and apply morphological cleanup to fill isolated holes and smooth obstacle boundaries. Let $\mathcal{X} \subset \mathbb{R}^2$ represent the map space and $\Omega \subset \mathcal{X}$ denote the obstacle areas. To model physical navigability, we compute an EDF over the obstacle-free space $\mathcal{X} \setminus \Omega$. Each free-space point $x \in \mathcal{X} \setminus \Omega$ is assigned a safety clearance $f(x) = \inf_{y \in \partial\Omega} \|x - y\|_2$, which quantifies its shortest distance to the obstacle boundaries $\partial\Omega$. Building upon this distance field, a Generalized Voronoi Diagram (GVD)~\cite{aurenhammer1991voronoi,wu2024voronav} is then extracted as a set of points equidistant to at least two closest obstacle boundaries:
\begin{equation}
\begin{aligned}
\mathcal{G}_{GVD} = \bigl\{x \in \mathcal{X} \setminus \Omega \mid{}& \exists\, \omega_i \neq \omega_j \in \partial\Omega, \\
& \|x - \omega_i\|_2 = \|x - \omega_j\|_2 = f(x)\bigr\}
\end{aligned}
\end{equation}
The resulting $\mathcal{G}_{GVD}$ serves as the geometric basis for determining discrete inter-room navigability. To be specific, the raw skeleton of $\mathcal{G}_{GVD}$ is first refined by merging proximate points and eliminating trivial forks. Subsequently, the intersections and endpoints of this skeleton are extracted as a set of waypoints $\mathcal{W}$. For each room node $v^R_i$ with centroid $p^R_i$, we project it onto its nearest waypoint to obtain a set of projected nodes $\mathcal{W}' = \{w_i \mid w_i = \operatorname*{argmin}_{w \in \mathcal{W}} \|p^R_i - w\|_2\}$. Ultimately, an inter-room edge $e^{RR}_{ij} \in \mathcal{E}^{RR}_{s_k}$ will be constructed only when a directly navigable path $\pi(w_i, w_j) \subset \mathcal{G}_{GVD}$ exists, satisfying $\forall p \in \pi(w_i, w_j) \setminus \{w_i, w_j\}, p \notin \mathcal{W}'$, thereby systematically filtering out redundant transitive or unreachable edges.

In the second local stage, we conduct adaptive sparsification for object nodes grouped within each independent room. Existing approaches~\cite{armeni20193d,gu2024conceptgraphs,yin2024sgnav} mainly rely on fixed spatial heuristics to determine object-level edge connectivity. However, such rigid heuristics often struggle with heterogeneous object distributions, potentially leading to isolated nodes or redundant cliques. To address this limitation, we formulate a density-aware affinity $A^{(r)} \in \mathbb{R}^{|\mathcal{V}^O_{(r)}| \times |\mathcal{V}^O_{(r)}|}$ to adaptively quantify the spatial affinity between intra-room object pairs:
\begin{equation}
\begin{aligned}
A^{(r)}_{ij} &= \exp\left(-\frac{\|p^O_i - p^O_j\|_2^2}{2\sigma_i\sigma_j}\right), \\
&\hspace{2em} \forall v^O_i, v^O_j \in \mathcal{V}^O_{(r)}
\end{aligned}
\end{equation}
where $p^O_i$ and $p^O_j$ denote the spatial centroids derived from registered point clouds $\mathbf{P}(v^O_i)$ and $\mathbf{P}(v^O_j)$ of the corresponding object nodes, and $\sigma_i$ is a local scale parameter defined as the Euclidean distance from $v^O_i$ to its $k_{\sigma}$-th nearest neighbor within room $r$. We set $k_\sigma=K$, so that local scale estimation and mutual-neighbor topology sparsification are under a consistent neighborhood standard. Candidate edges are then sparsified by a mutual $K$-nearest-neighbor topology, retaining only reciprocal top-$K$ connections within each room. The refined candidate edge set of our scene graph is the union of these locally sparsified subgraphs:
\begingroup
\setlength{\abovedisplayskip}{3pt plus 1pt minus 1pt}
\setlength{\belowdisplayskip}{3pt plus 1pt minus 1pt}
\begin{equation}
    \tilde{\mathcal{E}}^{OO}_{s_k} =
    \bigcup_{r \in \mathcal{V}^R_{s_k}}
    \Bigl\{e^{OO}_{ij} \mid j \in \mathcal{N}_K(i) \land i \in \mathcal{N}_K(j)\Bigr\}
\end{equation}
\endgroup
where $\mathcal{N}_K(i)$ denotes the top-$K$ neighbors of $v^O_i$ ranked by affinity. Moreover, when $|\mathcal{V}^O_{(r)}| \le K$, we directly construct a fully connected object subgraph within room $r$ instead of applying mutual-$K$ sparsification. Our topology sparsification explicitly bounds the global edge complexity to $\mathcal{O}(K|\mathcal{V}^O_{s_k}|)$ while preserving essential relational cues for subsequent edge classification.

\subsubsection{Open-Vocabulary Edge Classification via Multimodal Distillation}

\begin{figure*}[t]
\centering
\includegraphics[width=\textwidth]{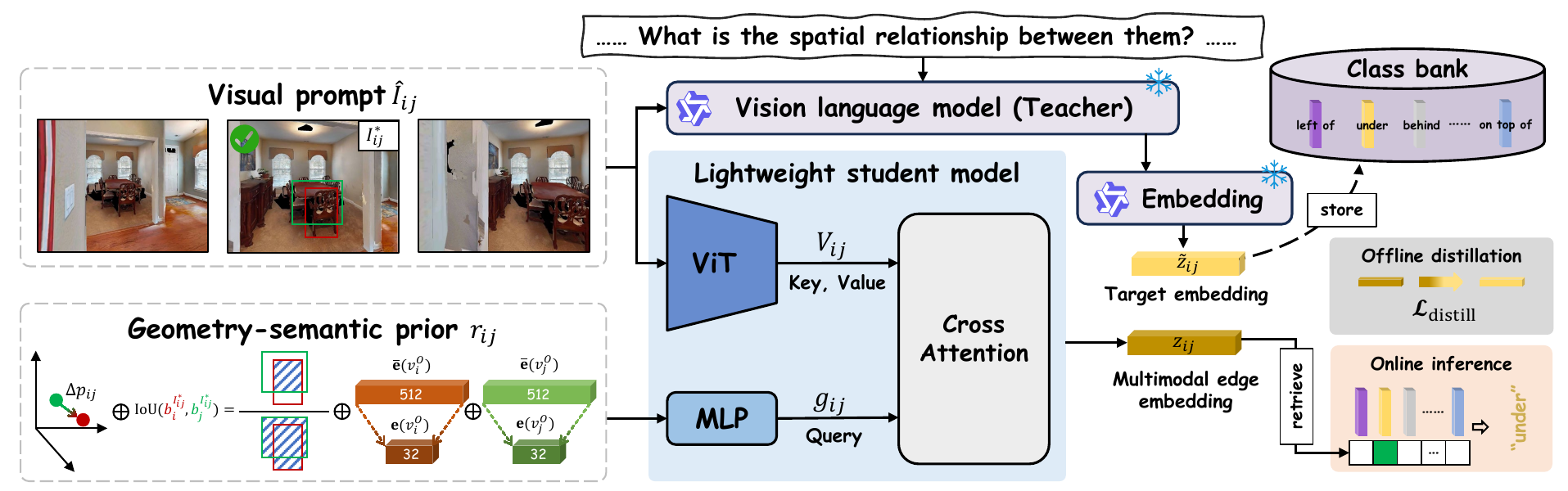}
\caption{Open-vocabulary edge classification of the AESG approach. To ensure inference efficiency, the relational reasoning capability of a VLM teacher is distilled into a lightweight student model by aligning their representations in a shared multimodal embedding space. The snowflake icon indicates that the corresponding module parameters are kept frozen.}
\label{fig:class}
\end{figure*}

For the remaining edges $e_{ij} \in \tilde{\mathcal{E}}^{OO}_{s_k}$, directly querying a VLM to classify them would incur prohibitive latency. To guarantee efficiency, we distill VLM's open-vocabulary relation understanding into a lightweight student model, which performs edge classification in a shared multimodal embedding space. The overall process of distillation and classification is illustrated in Figure~\ref{fig:class}.

The student model takes a visual prompt and a geometry-semantic prior as input. We construct the prompt by reusing visual context memories from node registration, identifying co-visible frames shared by the object pair $(v_i^O, v_j^O)$:
\begin{equation}
\begin{aligned}
    \mathcal{C}_{ij} = \Bigl\{I \;\Bigm|\;& (I,b_i^I,\rho_i^I)\in\mathcal{M}(v_i^O), \\
    & (I,b_j^I,\rho_j^I)\in\mathcal{M}(v_j^O)\Bigr\},
\end{aligned}
\end{equation}
where $I$ is a memorized RGB frame, $b_i^I, b_j^I$ are the corresponding bounding boxes, and $\rho_i^I,\rho_j^I$ are the corresponding detection confidences. If $\mathcal{C}_{ij}\neq \emptyset$, we select the most reliable frame $I_{ij}^*=\operatorname*{argmax}_{I\in \mathcal{C}_{ij}} \min(\rho_i^I,\rho_j^I)$. Drawing $b_i^{I_{ij}^*}$ and $b_j^{I_{ij}^*}$ directly on $I_{ij}^*$ yields the visual prompt $\hat{I}_{ij}$.

Simultaneously, we formulate a geometry-semantic prior $r_{ij}$. After projecting the 512-dimensional node semantic embeddings $\mathbf{e}(v_i^O)$ and $\mathbf{e}(v_j^O)$ into compact 32-dimensional representations $\bar{\mathbf{e}}(\cdot)$, we define $r_{ij}$ as:
\begin{equation}
\begin{aligned}
    r_{ij} ={}& \Delta p_{ij} \oplus \operatorname{IoU}\!\left(b_i^{I_{ij}^*}, b_j^{I_{ij}^*}\right) \\
    &\oplus\, \bar{\mathbf{e}}(v_i^O) \oplus \bar{\mathbf{e}}(v_j^O)
\end{aligned}
\end{equation}
where $\oplus$ denotes concatenation, $\Delta p_{ij}$ is the normalized relative translation between object centroids, and $\operatorname{IoU}(\cdot,\cdot)$ is the 2D box overlap. Thanks to earlier topology sparsification, candidate edges are reduced to $\mathcal{O}(K|\mathcal{V}^O_{s_k}|)$, ensuring tractable pairwise encoding.

A lightweight edge encoder then processes both inputs. A Vision Transformer extracts a visual token sequence $V_{ij}$ from $\hat{I}_{ij}$, while a shallow MLP maps $r_{ij}$ to a compact prior embedding $g_{ij}\in\mathbb{R}^d$ ($d=512$). A cross-attention module then fuses them with $g_{ij}$ as the query and $V_{ij}$ as keys/values, to yield the multimodal edge embedding $z_{ij}\in\mathbb{R}^d$.

During offline training, we query the Qwen3-VL 8B~\cite{bai2025qwen3vl} teacher using $\hat{I}_{ij}$ and the prompt: \textit{``In the image, the red bbox marks the \{${object}_1$\} at \{${bbox}_1$\}, and the green bbox marks the \{${object}_2$\} at \{${bbox}_2$\}. What is the spatial relationship between them? Answer with only a word or short phrase describing the relationship.''} The output serves as an open-vocabulary edge class description, which a frozen Qwen3-Embedding-4B~\cite{zhang2025qwen3e} subsequently maps into a target embedding $\tilde{z}_{ij}$. We align student and teacher embeddings via a temperature-scaled contrastive loss~\cite{lee2025vlsi}:
\begin{equation}
\begin{aligned}
    \mathcal{L}_{\text{distill}} ={}&
    -\frac{\mathrm{sim}(z_{ij},\tilde{z}_{ij})}{\tau} \\
    &+ \log\!\sum_{e_{mn}\in\mathcal{B}}
    \exp\!\left(\frac{\mathrm{sim}(z_{ij},\tilde{z}_{mn})}{\tau}\right)
\end{aligned}
\end{equation}
where $\mathrm{sim}(\cdot,\cdot)$ is cosine similarity, $\tau$ is a learnable temperature, and $\mathcal{B}$ is the mini-batch. Here, non-matching teacher embeddings $\tilde{z}_{mn}$ for other edges $e_{mn} \in \mathcal{B}$ naturally act as in-batch negatives.

During online inference, the student performs non-autoregressive open-vocabulary edge classification. We build a class bank $\mathcal{Q}$ from the unique offline teacher-generated edge categories, encoding each $y\in\mathcal{Q}$ into an anchor $\tilde{z}_y=\Psi_{\text{text}}(y)$. The edge class is predicted via nearest-neighbor retrieval: $y^*=\operatorname*{argmax}_{y\in\mathcal{Q}} \mathrm{sim}(z_{ij},\tilde{z}_y)$, which preserves the teacher's open-vocabulary classification space without requiring a fixed head.

\subsubsection{LLM-based Scene Graph Reasoning via Chain-of-Thought}

Ultimately, the hierarchical scene graph $\mathcal{G}_{s_k}$ is serialized into a textual format, comprising tuples of the form $\langle \text{room\_id}, \text{object}_1, \text{edge}, \text{object}_2 \rangle$. Based on this structural scene representation, System 2 employs Qwen3-8B~\cite{yang2025qwen3} to derive high-level cognitive guidance. To bridge structural memory and actionable navigation policies without incurring prohibitive latency, we prompt the LLM with a deterministic CoT sequence, which enforces strict output parsing and injects structured context at each phase, rather than relying on open-ended generation. Specifically, this deterministic CoT sequence is executed across four sequential steps:
\begin{itemize}
    \item \textbf{Room node captioning:} The LLM first infers the semantic identity of each $\text{room\_id}$ within the scene graph, by grouping and analyzing its associated object nodes: \textit{``Given the hierarchical scene graph: \{scene\_graph\}, identify the room type for each \{room\_id\} based on the associated object nodes. Answer with only one short room-type word/phrase for each \{room\_id\}.''}
    
    \item \textbf{Room-level score initialization:} The LLM then assigns a room-level prior score to each room node by leveraging the commonsense co-occurrence between the inferred room caption and the goal object. This step captures the coarse global context before introducing finer relational evidence: \textit{``Given the room types of all rooms: \{room\_list\}, and the goal object: \{goal\_object\}, assign a prior relevance score to each room based on commonsense. Answer with only one float value between $0.0$ and $1.0$ for each room.''}
    
    \item \textbf{Object-centric subgraph verification:} Next, we perform graph-grounded verification on object-centric local subgraphs. For each object node, the LLM examines whether its local relational evidence within the scene graph supports, weakens, or remains neutral toward the presence of goal object: \textit{``Given the hierarchical scene graph: \{scene\_graph\}, analyze the local relational evidence centered on each object node, and determine whether it supports, weakens, or remains neutral toward the presence of the \{goal\_object\}. Answer with only one of the following for each object node: Support, Weaken, or Neutral.''}
    
    \item \textbf{Final score deduction:} Finally, the LLM performs a synthesis by combining the room-level prior score from Step 2 with the object-centric evidence verified in Step 3, yielding a quantitative relevance estimate for each object node: \textit{``Given the room-level prior scores and the object-centric evidence for all object nodes, estimate the final relevance of the \{goal\_object\} for each object node. Answer with only one float value between $0.0$ and $1.0$ for each object node.''}
\end{itemize}

The resulting object-level relevance scores $S_\text{rel}$ are returned to System 1, where they serve as high-level cognitive guidance for frontier evaluation and selection during reactive exploration.
\subsection{Mode-Adaptive Coordinator for System Interaction}\label{mac}

The core efficacy of FS-Nav lies in the collaboration between dual systems. A purely asynchronous mode guarantees reactive efficiency but risks sub-optimal exploration relying on stale cognitive guidance. Conversely, a strictly synchronous mode always causes inefficient halting, violating our fast-slow philosophy. To balance the accuracy-efficiency trade-off, we propose a Mode-Adaptive Coordinator (MAC). Rather than relying on rigid rule-based heuristics, MAC operates under a principled supervisory policy for adaptive compute allocation. By default, our FS-Nav operates asynchronously: System 2 runs in the background, while System 1 pulls the latest available $S_{\text{rel}}$ without waiting at every step. MAC triggers synchronous System 2 deliberation only when the expected value of fresh guidance outweighs its latency penalty.

To assess the local exploration potential, our MAC analyzes the statistical distribution of commonsense relevance priors~\cite{zhou2023esc} among newly detected objects $\mathcal{O}_{\text{new}}$. Relying solely on the maximum relevance prior score is vulnerable to false-positive outliers, whereas averaging them inevitably dilutes the signal amid background noise. Therefore, we define the prior metric $\gamma_\text{entry}$ as the average of peak relevance and contextual mean. Let $s(o_j) = \rho_{o_j} \cdot P_\text{rel}(c(o_j), c(o_\text{goal}))$ denote the relevance prior score of newly observed object $o_j \in \mathcal{O}_{\text{new}}$, where $\rho_{o_j}$ denotes the detection confidence, $c(\cdot)$ represents the category label, and $P_\text{rel}(\cdot, \cdot)$ signifies the commonsense quantified cross-category relevance. The metric $\gamma_\text{entry} \in [0,1]$ is then formulated as $\gamma_\text{entry} = (s_{\max} + \bar{s})/2$, where $s_{\max}$ and $\bar{s}$ denote the maximum and mean of the relevance prior scores $s(o_j)$, respectively. The dual-system transitions to synchronous mode when this metric exceeds the entry threshold $\tau_\text{entry}$, ensuring computation is allocated exclusively to significant cues.

Our MAC also employs an exit trigger to prevent premature mode collapse. Since the prior metric $\gamma_\text{entry}$ for $\mathcal{O}_{\text{new}}$ is instantaneous and vanishes once processed, we introduce a persistent maintenance assessment based on the semantic distribution of nearby candidate targets. Specifically,  we define a set of local frontiers $\mathcal{F}_{\text{local}} = \{f_i \mid \|\mathbf{p}_{f_i} - \mathbf{p}_a\| \le d_{\text{local}}\}$ comprising all candidate targets within a radius $d_{\text{local}}$ from the agent position $\mathbf{p}_a$, where $d_{\text{local}}$ aligns with the neighborhood radius $d_{\text{n}}$ defined in Sec.~\ref{fast}. To ensure robustness, if no local frontiers exist ($|\mathcal{F}_{\text{local}}|=0$), the maintenance metric will be set as nullified ($\gamma_\text{exit} = 0$). Otherwise, mirroring the entry formula, we compute $\gamma_\text{exit} = (S_{\max}+\bar{S})/2$ with the maximum ($S_{\max}$) and mean ($\bar{S}$) of the fused frontier scores within $\mathcal{F}_{\text{local}}$. MAC maintains synchronous collaboration as long as the agent navigates a promising region. Once this local semantic distribution drops below the exit threshold ($\gamma_\text{exit} < \tau_\text{exit}$), MAC concludes that high-cost reasoning is no longer justifiable and reverts to the asynchronous mode.

\section{Experimental Results}\label{exp}

\subsection{Experimental Settings}
\subsubsection{Benchmarks}
Three classical benchmarks are selected for our ZSON evaluation: Matterport3D (MP3D)~\cite{chang2017mp3d}, Habitat-Matterport3D (HM3D)~\cite{ramakrishnan2021hm3d}, and RoboTHOR~\cite{deitke2020robothor}. All the experiments are directly conducted on their validation sets. In the Habitat ObjectNav Challenge~\cite{chang2017mp3d}, MP3D introduces a validation set with 11 scenes, 21 object categories, and 2195 episodes. HM3D comprises 20 more complicated scenes with 6 categories and 2000 validation episodes. Similarly, the RoboTHOR ObjectNav Challenge provides an 1800-episode validation set with 15 scenes and 12 categories.

\subsubsection{Implementation Details}\label{detail}
Experiments on all benchmarks are conducted on a single NVIDIA RTX 4090 24GB GPU with locally deployed Qwen3-8B~\cite{yang2025qwen3}, Qwen3-VL-8B~\cite{bai2025qwen3vl}, and Qwen3-Embedding-4B~\cite{zhang2025qwen3e}. The agent camera height is set as 0.88$m$ with a horizontal field-of-view of 79$^\circ$, which captures ego-centric 480$\times$640 RGB-D observation streams. The occupancy map is represented as an 800$\times$800 grid under a resolution of 0.05$m$, which can encompass all validation scenes of the aforementioned benchmarks. Regarding the evaluation protocol (Sec.~\ref{formulation}), the task success distance $\tau_\text{success}$ and timestep threshold $\tau_\text{step}$ are set as 0.1$m$ and 500 steps, respectively. The action space $\mathcal{A}$ is fixed as $stop$, $move\_forward$, $turn\_left$, and $turn\_right$, where every movement takes 0.25$m$, while every rotation takes 30$^\circ$.

The dual-system is implemented as an event-driven producer-consumer pipeline, where System 1 runs the main low-latency execution loop and System 2 runs as a background reasoning worker. The two systems communicate through keyframe cache and frontier score fusion. In System 1, the neighborhood radius is set to $d_{\text{n}}=2m$, with which the $d_{\text{local}}$ of MAC is kept consistent. The decay rate $k$ of Eq.~\ref{eq:lambda_decay} is set as 0.1 (ablated in Sec.~\ref{hyper}). During the AESG construction in System 2, we use 1.1 for the similarity threshold $\tau_\text{sim}$. The nearest neighbor threshold $\tau_\text{nn}$ in Eq.~\ref{eq:obj_sim} and the voxel size for point cloud downsampling in Eq.~\ref{eq:obj_fuse} are both set as 0.025$m$. The neighborhood size for topology sparsification is set to $K=3$. The student model of multimodal distillation is trained for 100 epochs via AdamW with initial learning rate $1\times10^{-4}$, batch size 32, weight decay $1\times10^{-2}$, 5-epoch warmup, and initial temperature 0.07. The entry and exit thresholds of MAC are set to $\tau_\text{entry}=0.7$ and $\tau_\text{exit}=0.5$, respectively.

\subsubsection{Evaluation Metrics}
The evaluation metrics include Success Rate (SR), and Success weighted by Path Length (SPL), which are standard metrics for ZSON~\cite{anderson2018evaluation,anderson2018vision}. Let $N_t$ denote the total number of episodes, $N_s$ the count of successful episodes, $L_i^o$ the oracle shortest path length for the $i$-th validation episode, and $L_i^a$ its actual path length. SR and SPL are then calculated as follows:
\begin{equation}
\begin{aligned}
\text{SR} &= \frac{N_s}{N_t}, \\
\text{SPL} &= \frac{1}{N_t} \sum_{i=1}^{N_t}
\frac{L_i^o}{\max(L_i^a, L_i^o)}\mathbb{I}_i
\end{aligned}
\end{equation}
with $\mathbb{I}_i=1$ indicating task success and $\mathbb{I}_i=0$ otherwise. Furthermore, we also evaluate Average Step Latency (ASL) in milliseconds to assess system efficiency.

\subsection{Comparison with State-of-the-art}\label{comparison}
Quantitative comparisons between the proposed FS-Nav and existing SOTA ZSON baselines are presented in Table~\ref{tab:comparison}. It is worth noting that our FS-Nav reported here represents the optimal configuration, adopting ApexNav~\cite{zhang2025apexnav} as its System 1 base. As evidenced by the comparative results, our FS-Nav achieves the strongest overall performance across the three benchmarks. On the MP3D benchmark, FS-Nav achieves a best SR of 41.3\%, surpassing the heavy LM-based UniGoal~\cite{yin2025unigoal} with a 1.5\% relative enhancement. In terms of SPL, FS-Nav also yields a 3.4\% relative improvement over the runner-up method~\cite{zhang2025apexnav}. The advantage of FS-Nav becomes more pronounced on HM3D. Specifically, our FS-Nav achieves the highest accuracy, with a 3.7\% relative enhancement in SR and a 2.7\% relative increase in SPL. Likewise, FS-Nav maintains its leadership on the RoboTHOR benchmark, securing the highest SR and SPL, which correspond to 3.5\% and 2.8\% relative performance improvements, respectively. In terms of efficiency, compared with LM-based baselines that place slow reasoning sequentially on the pipeline, FS-Nav achieves substantially lower ASL while maintaining high navigation accuracy. In summary, our FS-Nav successfully reconciles the long-standing conflict between accuracy and efficiency in ZSON, leveraging the synergy of its parallel dual-system framework to advance the paradigm of LM-based zero-shot object navigation.

\begin{table*}[t]
\centering
\caption{Comparisons with state-of-the-art zero-shot object navigation methods on the MP3D/HM3D/RoboTHOR validation sets. The baselines are grouped into LM-free methods (top section) and LM-based methods (bottom section). SR, SPL, and ASL denote Success Rate (\%), Success-weighted Path Length (\%), and Average Step Latency (ms), respectively. Bold values indicate the best performance. \texttt{N/A} indicates a non-reproducible result. $\dagger$ denotes results reproduced by us under the unified evaluation protocol, while $\ddagger$ denotes literature-reported results.}
\setlength{\tabcolsep}{2.4pt}
\begin{tabular}{lccccccccc}
\toprule
\multirow{2}{*}{Method}
& \multicolumn{3}{c}{MP3D}
& \multicolumn{3}{c}{HM3D}
& \multicolumn{3}{c}{RoboTHOR} \\
\cmidrule(lr){2-4} \cmidrule(lr){5-7} \cmidrule(lr){8-10}
& SR $\uparrow$ & SPL $\uparrow$ & ASL $\downarrow$
& SR $\uparrow$ & SPL $\uparrow$ & ASL $\downarrow$
& SR $\uparrow$ & SPL $\uparrow$ & ASL $\downarrow$ \\
\midrule
ZSON$^{\ddagger}$~\cite{majumdar2022zson}
& 15.3 & 4.8 & \texttt{N/A}
& 25.5 & 12.6 & \texttt{N/A}
& \texttt{N/A} & \texttt{N/A} & \texttt{N/A} \\

CoW$^{\dagger}$~\cite{gadre2023cow}
& 8.7 & 3.8 & \textbf{253.0}
& 6.0 & 3.9 & \textbf{249.7}
& 29.8 & 17.7 & \textbf{277.1} \\

VLFM$^{\dagger}$~\cite{yokoyama2024vlfm}
& 36.4 & 17.5 & 390.2
& 52.5 & 30.4 & 398.4
& 42.4 & 23.0 & 413.1 \\

ApexNav$^{\dagger}$~\cite{zhang2025apexnav}
& 39.2 & 17.8 & 438.4
& 59.6 & 33.0 & 426.1
& 48.2 & 25.0 & 459.5 \\

\midrule

ESC$^{\ddagger}$~\cite{zhou2023esc}
& 28.7 & 14.2 & \texttt{N/A}
& 39.2 & 22.3 & \texttt{N/A}
& 38.1 & 22.2 & \texttt{N/A} \\

L3MVN$^{\ddagger}$~\cite{yu2023l3mvn}
& 34.9 & 14.5 & \texttt{N/A}
& 48.7 & 23.0 & \texttt{N/A}
& 41.2 & 22.5 & \texttt{N/A} \\

OpenFMNav$^{\ddagger}$~\cite{kuang2024openfmnav}
& 37.2 & 15.7 & \texttt{N/A}
& 52.5 & 24.1 & \texttt{N/A}
& 44.1 & 23.3 & \texttt{N/A} \\

TopV-Nav$^{\ddagger}$~\cite{zhong2024topvnav}
& 35.2 & 16.4 & \texttt{N/A}
& 52.0 & 28.6 & \texttt{N/A}
& \texttt{N/A} & \texttt{N/A} & \texttt{N/A} \\

SG-Nav$^{\dagger}$~\cite{yin2024sgnav}
& 40.2 & 16.0 & 2353.2
& 54.0 & 24.9 & 2344.1
& 47.5 & 24.0 & 2402.8 \\

UniGoal$^{\dagger}$~\cite{yin2025unigoal}
& 40.7 & 16.2 & 2485.9
& 54.4 & 25.1 & 2464.3
& 47.8 & 24.1 & 2511.5 \\

\midrule
\textbf{FS-Nav~(Ours)}
& \textbf{41.3} & \textbf{18.4} & 812.1
& \textbf{61.8} & \textbf{33.9} & 802.6
& \textbf{49.9} & \textbf{25.7} & 834.2 \\
\bottomrule
\end{tabular}
\label{tab:comparison}
\end{table*}

\subsection{Ablation Studies}\label{sec:ablation}
\subsubsection{Effect of the Parallel Dual-System Architecture}
To investigate the effectiveness of our parallel dual-system architecture, we conduct ablation studies by integrating FS-Nav with three representative LM-free ZSON baselines as its System 1 bases: CoW~\cite{gadre2023cow}, VLFM~\cite{yokoyama2024vlfm}, and ApexNav~\cite{zhang2025apexnav}. These baselines delineate the evolutionary trajectory of LM-free ZSON methods: starting with CoW, which established the modular pipeline with FBE; progressing to VLFM, which explored module-level optimizations via BLIP-based decision-making and RL-based planning; and culminating in the current SOTA, ApexNav, which pursued strategic innovation from a more holistic perspective.
\begin{table*}[t]
\centering
\caption{Ablation results of the parallel dual-system architecture with different LM-free ZSON baselines in the FS-Nav framework. Except for the FBE module, which is upgraded to enable dual-system collaboration, the original module configurations of the three baselines are retained.}
\setlength{\tabcolsep}{7pt}
\renewcommand{\arraystretch}{1.15}
\begin{tabular}{lccc}
\toprule
\multirow{2}{*}{Method} & \multicolumn{3}{c}{Success Rate---SR (\%) $\uparrow$}\\
\cmidrule(lr){2-4}
& MP3D & HM3D & RoboTHOR\\
\midrule
FS-Nav w/o System 2 (CoW base) & 8.7 & 6.0 & 29.8\\
FS-Nav full (CoW base) & 21.3 & 33.6 & 39.1\\
\midrule
FS-Nav w/o System 2 (VLFM base) & 36.4 & 52.5 & 42.4\\
FS-Nav full (VLFM base) & 38.2 & 54.5 & 44.3\\
\midrule
FS-Nav w/o System 2 (ApexNav base) & 39.2 & 59.6 & 48.2\\
FS-Nav full (ApexNav base) & 41.3 & 61.8 & 49.9\\
\bottomrule
\end{tabular}
\label{tab:ablation_dual_system}
\end{table*}

As illustrated in Table~\ref{tab:ablation_dual_system}, integrating these baselines into our parallel dual-system architecture consistently yields performance gains across all benchmarks. For the early baseline, CoW, the introduction of FS-Nav delivers dramatic advancements, universally achieving a relative SR boost of over 30\%. Similarly, our framework secures robust enhancements with the most recent baselines, VLFM and ApexNav. The ablation results validate two critical insights: First, the parallel collaboration of fast execution and slow reasoning can effectively enhance navigation accuracy by injecting scene context reasoning through a latency-mitigating framework innovation. Second, our FS-Nav framework exhibits plug-and-play universality, demonstrating its potential as a general enhancement module compatible with various LM-free ZSON methods.


\subsubsection{Effect of the AESG Approach}

We analyze the contribution of AESG from three aspects: topology sparsification, multimodal distillation, and the structured CoT reasoning process (room-level reasoning, object-centric subgraph verification). Note that keyframe caching is not included as a standard ablation. Since it is a structural prerequisite for asynchronous system-level adaptation, removing it would invalidate the intended decoupling between the dual systems.

\begin{table*}[t]
\centering
\caption{Ablation results of the AESG approach on the HM3D validation set. We analyze the impact of topology sparsification, multimodal distillation, and two optional reasoning steps in the structured CoT process on navigation performance and system latency.}
\setlength{\tabcolsep}{9pt}
\renewcommand{\arraystretch}{1.15}
\begin{tabular}{lccc}
\toprule
Ablation Setting & SR (\%) $\uparrow$ & SPL (\%) $\uparrow$ & ASL (ms) $\downarrow$\\
\midrule
w/o topology sparsification & 61.9 & 33.8 & 1296.6\\
w/o multimodal distillation & 62.3 & 34.2 & 1883.2\\
w/o room-level reasoning & 60.7 & 33.0 & 759.5\\
w/o object-centric subgraph verification & 60.1 & 32.8 & 694.7\\
\midrule
FS-Nav (full AESG) & 61.8 & 33.9 & 802.6\\
\bottomrule
\end{tabular}
\label{tab:ablation_AESG}
\end{table*}

As shown in Table~\ref{tab:ablation_AESG}, removing topology sparsification yields comparable SR/SPL but increases ASL from $802.6$ ms to $1296.6$ ms, indicating that dense object-object connectivity brings limited navigation benefit while significantly increasing graph construction and relation-processing overhead. Replacing multimodal distillation with VLM-based edge classification slightly improves SR/SPL, but increases ASL to $1883.2$ ms, showing that the lightweight classifier preserves most relational reasoning ability at much lower inference cost. For the structured CoT reasoning process, removing room-level reasoning or object-centric subgraph verification reduces SR/SPL to $60.7/33.0$ and $60.1/32.8$, respectively. This suggests that these reasoning steps provide useful hierarchical priors and local evidence checking for System 2, rather than serving as redundant sources of system complexity. In contrast, the full AESG does not aim to maximize accuracy alone, but to achieve a more favorable accuracy-efficiency trade-off for dual-system collaboration.

\subsubsection{Effect of the MAC Module}

We further evaluate the proposed MAC-based adaptive interaction against two static interaction baselines: Async-only mode, where the dual systems operate completely asynchronously; and Sync-only mode, where System 1 is forced to synchronize with System 2, mimicking the serial architecture.

\begin{table*}[t]
\centering
\caption{Ablation results of the proposed MAC module on the HM3D validation set. We compare the adaptive MAC interaction against static asynchronous (Async-only) and synchronous (Sync-only) modes.}
\setlength{\tabcolsep}{9pt}
\renewcommand{\arraystretch}{1.15}
\begin{tabular}{lccc}
\toprule
Interaction Mode & SR (\%) $\uparrow$ & SPL (\%) $\uparrow$ & ASL (ms) $\downarrow$ \\
\midrule
Async-only (w/o MAC) & 59.9 & 32.8 & 473.3 \\
Sync-only (w/o MAC) & 62.5 & 34.2 & 1974.1 \\
\midrule
FS-Nav (w/ MAC) & 61.8 & 33.9 & 802.6\\
\bottomrule
\end{tabular}
\label{tab:ablation_mac}
\end{table*}

As presented in Table~\ref{tab:ablation_mac}, the Async-only mode achieves the lowest average latency but simultaneously suffers from the poorest navigation accuracy, which suggests that  the lack of fine-grained exploration prevents the agent from thoroughly investigating promising regions. Conversely, whereas the Sync-only mode guarantees high accuracy by enforcing the freshest cognitive guidance, it incurs a severe, prohibitive penalty in execution latency. Our FS-Nav with MAC strikes an optimal balance among all configurations. By adaptively triggering synchronization exclusively in high-value areas, it retains practical efficiency while securing a navigation accuracy comparable to the Sync-only mode. This result validates that our MAC can adaptively allocate computational resources, ensuring that meticulous LM-based reasoning is invoked solely for critical decision-making.

\subsubsection{Hyperparameter Sensitivity}\label{hyper}

\begin{figure*}[t]
\centering
\includegraphics[width=0.9\textwidth]{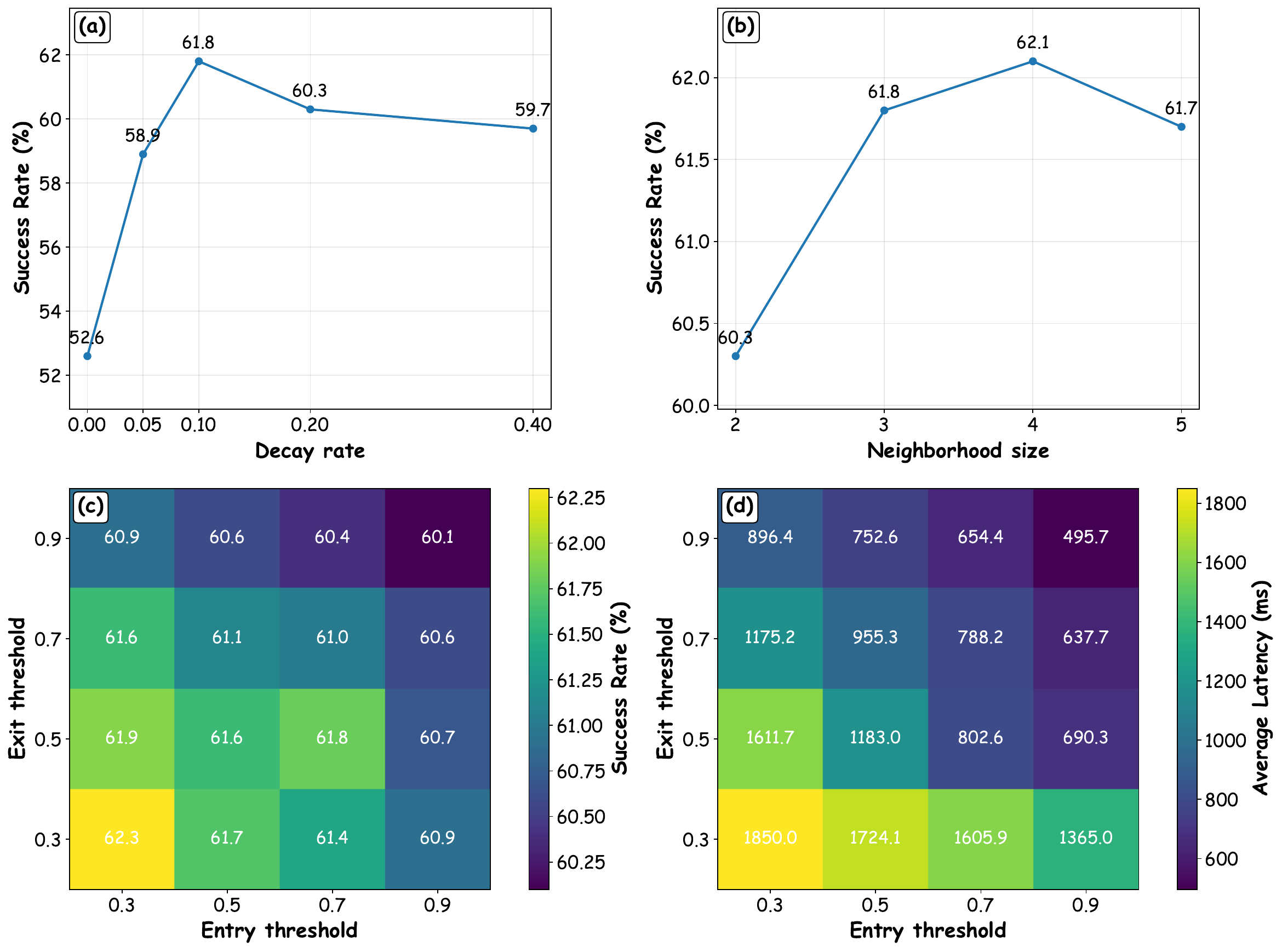}
\caption{Hyperparameter sensitivity of FS-Nav on the HM3D validation set. (a) Success Rate (SR) under different decay rates $k$ in the temporal reliability term. (b) SR under different neighborhood sizes $K$ used in topology sparsification. (c) SR under different MAC threshold pairs $(\tau_{\text{entry}}, \tau_{\text{exit}})$. (d) Average latency under different MAC threshold pairs.}
\label{fig:hyper}
\end{figure*}

To further examine the robustness of FS-Nav beyond component-level ablations, we conduct hyperparameter sensitivity experiments on the HM3D validation set by varying one factor at a time around the default setting while keeping all other hyperparameters fixed. Figure~\ref{fig:hyper} summarizes the representative trends of Success Rate (SR) and average latency with respect to the key hyperparameters in FS-Nav.

\textbf{Decay rate $k$.}
We assess the decay rate $k$ in $\lambda(\Delta s)=\exp(-k\Delta s)$ over five different values. As shown in Figure~\ref{fig:hyper}(a), SR first improves as $k$ increases from $0$ and reaches its peak at the moderate value $k=0.1$, after which it declines as the decay becomes overly aggressive. This trend confirms that temporal discounting is necessary for mitigating stale cognitive guidance from System 2. In particular, setting $k=0$ removes temporal decay and therefore tends to over-trust outdated guidance, whereas excessively large $k$ values suppress the contribution of System 2 too quickly, weakening the benefit of cognitive reasoning. Based on this trade-off, we adopt $k=0.1$ as the default setting in all subsequent experiments.

\textbf{Neighborhood size $K$.}
We further study the neighborhood size $K$ in topology sparsification by varying the mutual-$K$ parameter over $\{2,3,4,5\}$. As shown in Figure~\ref{fig:hyper}(b), the best SR is obtained at an intermediate neighborhood size, while both overly sparse and overly dense connectivity lead to inferior performance. When $K$ is too small, the sparsified topology may discard useful local relational cues required for scene reasoning. In contrast, when $K$ becomes too large, redundant edges introduce additional structural noise and increase computational overhead. Although $K=4$ yields a slightly higher SR than $K=3$, it also incurs an additional 288.3 ms latency for graph construction and reasoning due to the increased graph complexity. Considering this accuracy-efficiency trade-off, we adopt $K=3$ as the default neighborhood size.

\textbf{MAC thresholds $\tau_{\text{entry}}$ and $\tau_{\text{exit}}$.}
Finally, we analyze the sensitivity of the entry and exit thresholds in MAC, where $\tau_{\text{entry}},\tau_{\text{exit}} \in \{0.3,0.5,0.7,0.9\}$. The heatmaps in Figure~\ref{fig:hyper}(c)(d) demonstrate that different threshold pairs induce a clear trade-off between accuracy and efficiency. In general, lower thresholds yield higher SR because synchronous reasoning is triggered more readily and sustained more easily, allowing System 1 to access fresher cognitive guidance. However, this benefit comes at the cost of increased latency. Conversely, higher thresholds can reduce latency, but also weaken the utilization of fresh guidance and thus degrade SR. Among all candidate settings, $(\tau_{\text{entry}}, \tau_{\text{exit}})=(0.7, 0.5)$ provides the most favorable balance between accuracy and efficiency, achieving competitive accuracy while avoiding excessive latency associated with overly permissive switching. Therefore, the MAC thresholds are set to $\tau_{\text{entry}}=0.7$ and $\tau_{\text{exit}}=0.5$, respectively.

\subsection{Qualitative Results}\label{qualitative}

\begin{figure*}[t]
\centering
\includegraphics[width=\textwidth]{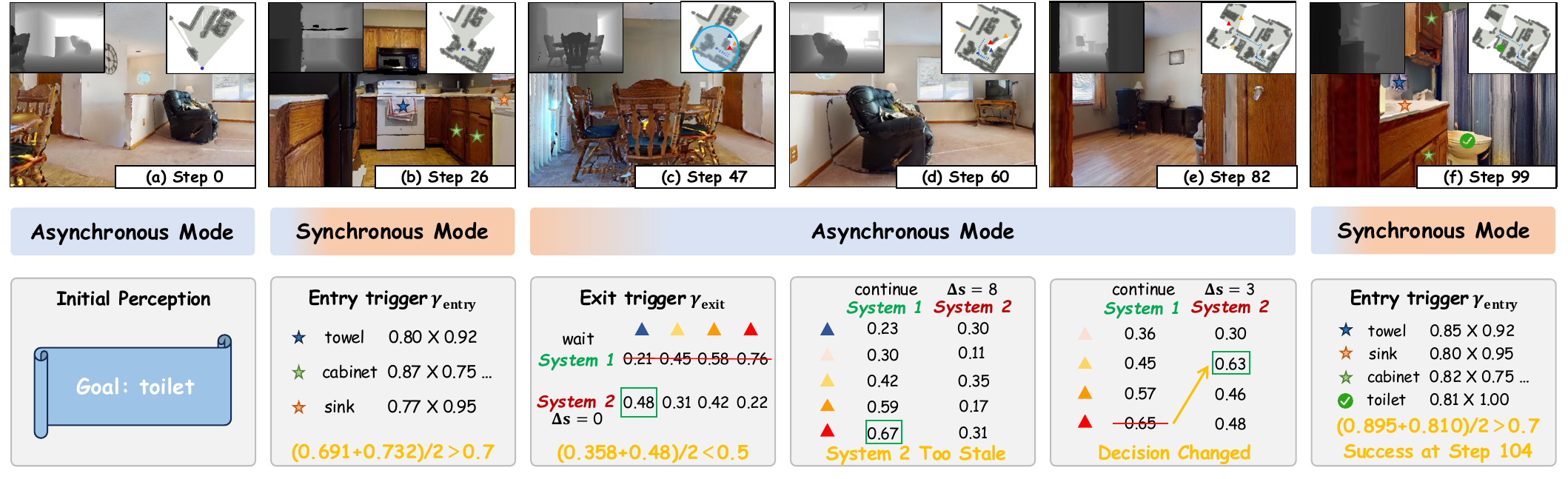}
\caption{Qualitative results of a typical zero-shot object navigation episode in the HM3D validation set with our proposed FS-Nav (ApexNav base), demonstrating MAC mode switches, System 1 continue/wait behavior, and the effect of System 2 guidance on frontier decision.}
\label{fig:res}
\end{figure*}

To qualitatively analyze the dual-system navigation process of FS-Nav, we visualize a typical ZSON episode from the HM3D validation set in Figure~\ref{fig:res}. This episode targets ``toilet'' as the goal category and is conducted using FS-Nav with ApexNav~\cite{zhang2025apexnav} as the System 1 base. The visualization highlights the key collaboration frames between the fast and slow systems, including MAC mode switches, System 1 continue/wait behavior, staleness $\Delta s$, and collaborative frontier decision by the dual systems. At the initial stage, FS-Nav operates in the asynchronous mode, where System 1 continues reactive exploration using the latest available guidance without waiting for System 2. At step 26, newly observed objects such as towel, cabinet, and sink activate the MAC entry condition, causing the system to switch to the synchronous mode. In this phase, System 1 waits for fresh System 2 reasoning before finalizing the frontier decision. After the synchronous update, the exit condition is satisfied at step 47, and the agent returns to asynchronous execution. During the following exploration, MAC does not blindly rely on System 2 outputs. For example, at step 60, $\Delta s=8$ indicates that the latest System 2 guidance has become too stale. The temporal reliability decay in the hybrid scoring mechanism of FS-Nav therefore down-weights the System 2 score, making the final frontier selection mainly rely on the currently more reliable System 1 score. In contrast, at step 82, the guidance remains sufficiently fresh and changes the selected frontier, showing how cognitive reasoning can still affect fast-system decision-making without blocking every step. Finally, when target-relevant evidence including toilet is observed at step 99, MAC re-triggers the synchronous mode and FS-Nav successfully reaches the goal at step 104. This example demonstrates how our FS-Nav coordinates asynchronous fast-slow collaboration and adaptive synchronous deliberation to balance navigation accuracy and efficiency.

\section{Discussion and Conclusions}\label{con}
In this article, we propose FS-Nav, a novel fast-slow dual-system framework for LM-based zero-shot object navigation. By decoupling the ZSON process into a fast System 1 for reactive execution and a slow System 2 for cognitive reasoning, FS-Nav improves the trade-off between navigation accuracy and computational efficiency. In System 1, we reformulate frontier-based decision-making as an interaction interface and design a hybrid scoring mechanism for effective dual-system collaboration. In System 2, the proposed Asynchronous and Efficient Scene Graph (AESG) bridges the frequency gap between reasoning and execution through keyframe caching, topology sparsification, and multimodal distillation. This AESG approach effectively reduces the computational overhead of scene context structuring and alleviates frequency misalignment during dual-system navigation. In addition, the proposed Mode-Adaptive Coordinator (MAC) serves as an adaptive regulator of system interaction, enabling selective slow-system intervention through entry and exit assessments defined on newly detected objects and local frontiers. Experimental results on standard benchmarks and ablation studies demonstrate the strong overall performance of FS-Nav and its superior accuracy-latency trade-off.

\textbf{Potential limitations and future work:} Despite these advantages of FS-Nav, several limitations remain. Asynchronous AESG updates may cause System 2 guidance to become stale more easily when the surrounding scene changes rapidly. Although MAC and temporal decay alleviate this issue, the temporal mismatch inherent in fast-slow coordination cannot be fully eliminated. Graph-grounded reasoning also remains dependent on upstream perception and graph construction, such that errors from ambiguous or erroneous scene evidence may still propagate and accumulate despite constrained CoT prompting and fallback parsing. At the system level, FS-Nav introduces additional computation from AESG maintenance and System 2 inference compared with purely LM-free execution. Topology sparsification limits local graph connectivity, but the number of accumulated graph nodes can still increase as exploration expands, leading to higher graph-maintenance and reasoning costs. Moreover, while FS-Nav is compatible with different large-model backbones, its absolute reasoning performance remains dependent on the capability of the selected model. The current evaluation is also confined to the scene and category distributions represented by MP3D, HM3D, and RoboTHOR. Generalization to broader or more specialized deployment scenarios, together with robustness to noise in real-world environments, therefore remains to be explored. Future work will proceed at three levels: enhancing robustness to temporal mismatch and uncertain scene evidence at the reasoning level, improving scene-graph scalability and large-model efficiency at the system level, and extending evaluation to more diverse and specialized environments toward real-world deployment.


\clearpage
\makeatletter
\global\@colht\textheight
\global\@colroom\textheight
\global\vsize\textheight
\makeatother

\end{document}